\pdfoutput=1
\documentclass[11pt]{article}
\usepackage[a4paper,margin=2.5cm]{geometry}
\usepackage[T1]{fontenc}
\usepackage[utf8]{inputenc}
\usepackage{lmodern}
\usepackage{microtype}
\usepackage{amsmath,amssymb}
\usepackage{booktabs,multirow}
\usepackage{graphicx}
\usepackage[table]{xcolor}
\usepackage[numbers,sort&compress]{natbib}
\usepackage[colorlinks=true,linkcolor=blue!50!black,citecolor=blue!50!black,urlcolor=blue!50!black]{hyperref}
\usepackage{caption}
\title{\textbf{Do Pathology Foundation Models Survive the Smartphone?}\\[3pt]
\large A Paired Evaluation of Nine Encoders on Microscope-Eyepiece Photographs}

\author{Hasnat Zafar$^{1,2,\dagger}$, Ali Zafar$^{1}$\\[8pt] \small $^{1}$ Independent researcher, \quad $^{2}$ Habib Clinic, Karor, Pakistan\\ \small $^{\dagger}$ Corresponding author.\\[4pt] \small\ttfamily mallikhasnat@gmail.com, allezafar@outlook.com}
\date{}

\begin{document}
\maketitle

\begin{abstract}
Pathology foundation models are trained and evaluated almost entirely on whole-slide scanner images, yet scanners are unaffordable for many low-resource laboratories, where a smartphone photograph taken through the microscope eyepiece is a low-cost alternative.
Whether current foundation models remain reliable on such images is unknown.
We present, to our knowledge, the first paired evaluation of pathology foundation models on smartphone-through-eyepiece photographs, using PLISM-sm, a public dataset in which the same tissue locations were imaged by seven whole-slide scanners and six smartphones under 13 staining conditions.
Across seven pathology and two general-purpose frozen encoders and 57{,}902 registered tiles, linear probes trained on scanner tiles lost 1.7--18.2 points of balanced accuracy on phone photographs with the pathology encoders (22.5 for an ImageNet baseline).
In a stricter within-stain analysis that keeps overlapping fields out of training, UNI2-h reached 79.5\% scanner and 77.1\% phone balanced accuracy on held-out tiles whose tissue type was represented in training, the smallest loss among the nine encoders (2.4 points, 95\% CI 1.0--3.6), whereas UNI best retrieved the matching scanner field (96.7\% top-1 within the same stain).
Across the six phones, lower relative sharpness tended to accompany larger losses (Spearman $\rho=-0.83$, exact $p=0.058$).
Feature centring, CORAL and few-shot adaptation helped weak encoders, but across three matched splits unadapted UNI2-h exceeded 10-shot H-optimus-0 by 0.3--1.3 points in phone balanced accuracy; one of three paired confidence intervals included zero.
Encoder choice for smartphone pathology should therefore be evaluated separately for tissue classification and field retrieval.
Code and results are released at \url{https://github.com/drhasnatzafar/plism-smartphone-fm}.
\end{abstract}

\section{Introduction}

Pathology foundation models are trained almost entirely on whole-slide scanner images, yet automated scanners cost tens of thousands of dollars~\cite{yu2017swsi} and are rare in many low-resource laboratories, including in Pakistan~\cite{zehra2023wayforward,zehra2023pakistan}.
In such settings, a smartphone mounted on an ordinary microscope is a low-cost way to digitise a slide~\cite{yu2017swsi}.

Computational pathology now rests on large self-supervised \emph{foundation models} that map a tissue tile to an embedding reused across tasks.
UNI~\cite{chen2024uni} and its successor UNI2-h~\cite{uni2h}, Prov-GigaPath~\cite{xu2024gigapath}, Virchow2~\cite{zimmermann2024virchow2}, Phikon-v2~\cite{filiot2024phikonv2} and H-optimus-0~\cite{saillard2024hoptimus} are vision transformers pre-trained with DINOv2-style self-supervision~\cite{oquab2024dinov2} on large collections of scanned whole-slide images; CONCH~\cite{lu2024conch} is trained contrastively on image--caption pairs.
Their robustness has been studied almost exclusively across scanners and staining protocols: embeddings separate medical centres more strongly than desirable~\cite{dejong2025unrobust,komen2026pathorob}; plismbench measures consistency across the scanners and stains of PLISM~\cite{filiot2025distill}; SPECTRA fine-tunes encoders against scanner and stain bias~\cite{kim2026spectra}; Schoenpflug et al.~\cite{schoenpflug2026protocol} derive a staining-robustness protocol; and Yajnik et al.~\cite{yajnik2026brittle} apply synthetic perturbations.

Smartphone photographs differ from scans in ways that scanner-to-scanner variation does not capture: optical blur and vignetting from the eyepiece, uncontrolled focus, illumination and white balance, phone-specific image processing, and compression; synthetic blur or colour shifts do not reproduce this chain.
Deep learning has been used to enhance smartphone microscopy images~\cite{rivenson2018mobile}, and task-specific models trained on scans have been transferred to phone images with mixed results: CLAM reported good adaptability~\cite{lu2021clam}, whereas a thyroid cytology model dropped from 97.8\% to 89.5\% AUC on smartphone images~\cite{assaad2023thyroid}.
Both pre-date foundation models.
The PLISM dataset~\cite{ochi2024plism} includes a smartphone subset, PLISM-sm, in which the \emph{same} tissue locations were imaged by seven scanners and six smartphones under 13 staining conditions and registered tile by tile, yet benchmarks built on PLISM~\cite{filiot2025distill,kim2026spectra,schoenpflug2026protocol} use only its scanner subset; its authors showed that smartphone images differ markedly from whole-slide images and evaluated a convolutional network pre-trained on PLISM, but not current foundation models~\cite{ochi2024plism}.
Whether the robustness of modern foundation models extends to smartphone photographs is, to our knowledge, untested.

In this work, we use the paired scanner and smartphone views of PLISM-sm to compare nine frozen encoders on tissue-type classification and on retrieval of the same microscopic field.
We show that robustness differs widely between models, that the best encoder depends on the task, that larger losses tend to accompany lower image sharpness, and that choosing a robust model gives at least as much as the best adaptation we tested.

\paragraph{Contributions.}
\begin{enumerate}
\item A paired evaluation of pathology foundation models on smartphone-through-eyepiece images, covering nine frozen encoders, six phones and seven scanners on 57{,}902 registered tiles, with group-disjoint cross-validation, group-level bootstrap confidence intervals and a spatially disjoint sensitivity analysis.
\item Four complementary measurements on the same tiles: paired embedding consistency, phone-to-scanner retrieval, scanner-to-phone transfer of tissue-type probes, and an exploratory per-phone analysis relating degradation to measurable image quality.
\item An evaluation of three inexpensive adaptations (per-device centring, CORAL, few-shot phone adaptation), showing that they at best match choosing a robust encoder.
\item Practical guidance for smartphone telepathology and released code and results.
\end{enumerate}

\section{Materials and methods}

\subsection{PLISM-sm}
PLISM~\cite{ochi2024plism} consists of serial sections of tissue microarrays containing 46 human tissue types from patients treated at a single hospital, stained under 13 haematoxylin--eosin conditions and imaged with seven whole-slide scanners (Hamamatsu NanoZoomer S360, S210, SQ and S60; Leica Aperio AT2 and GT450; Philips Ultrafast Scanner) and six smartphones (Samsung Galaxy S20 5G, Motorola moto g8, Xiaomi Redmi Note 9 Pro, Apple iPhone 6, Apple iPhone 13 mini and Transsion itel P33).
Each smartphone was attached to a different head of a multi-head discussion microscope (Olympus BX-53), and the phones photographed the same fields simultaneously at 400$\times$ magnification.
In PLISM-sm, each smartphone image served as the query for keypoint-based registration to the whole-slide image of the same stain, producing \emph{groups} of $512\times512$-pixel tiles: one tissue location under one stain, imaged by all 13 devices.
We use all 4{,}454 groups, i.e.\ $4454\times13=57{,}902$ tiles (31{,}178 scanner, 26{,}724 phone), streamed from the public release (CC~BY~4.0).
Each tile inherits the tissue type of its core.
Splits and resampling are grouped by tissue type and field coordinates. Because each stain is a separate serial section scanned with its own coordinates, this keeps each registered field (all 13 devices) on one side of a split, but does not exclude adjacent serial sections of the same region under other stains from the other side (Section~\ref{sec:limits}); we therefore call the splits \emph{group-disjoint}.

\subsection{Encoders}
We evaluate nine frozen encoders (Table~\ref{tab:probe}): seven pathology foundation models (UNI~\cite{chen2024uni}, UNI2-h~\cite{uni2h}, Prov-GigaPath~\cite{xu2024gigapath}, H-optimus-0~\cite{saillard2024hoptimus}, Virchow2~\cite{zimmermann2024virchow2}, Phikon-v2~\cite{filiot2024phikonv2}, CONCH v1~\cite{lu2024conch}) and two natural-image baselines (DINOv2-L~\cite{oquab2024dinov2} and an ImageNet-supervised ViT-B/16~\cite{dosovitskiy2021vit}).
Tiles are resized to each model's native input (224~px; 448~px for CONCH; for Prov-GigaPath, resized to 256~px and centre-cropped to 224~px, following its recipe) and normalised with each model's published statistics.
The slides were scanned at 0.22--0.26~$\mu$m/pixel~\cite{ochi2024plism}; assuming the 512-pixel crops keep this resolution, resizing to 224~px gives roughly 0.5--0.6~$\mu$m/pixel, close to 20$\times$ magnification.
We use each model's standard tile embedding (the pooled output; for Virchow2 the concatenation of the class token and mean patch token).
No weights are updated; inference runs in half precision.
We did not apply stain or colour normalisation: images enter each encoder as captured, since normalisation is rarely part of routine practice in laboratories without dedicated technical support, and we aimed to measure performance under realistic conditions.
CONCH v1.5, H-optimus-1 and H0-mini were not included (Section~\ref{sec:limits}).

\subsection{Measurements}

\paragraph{(a) Paired consistency.}
For each group we compute cosine similarities between L2-normalised embeddings of phone--scanner, scanner--scanner and phone--phone pairs, and between phone tiles and scanner tiles of \emph{different} locations as a reference.
Because raw cosine values are not comparable across embedding spaces, we report this mainly as a within-model diagnostic (Appendix).

\paragraph{(b) Cross-device retrieval.}
Each phone tile queries the tiles of one scanner at a time; a hit is that scanner's tile of the same registered group (same field and stain), and results are averaged over the 42 phone--scanner pairs.
In the \emph{same-stain gallery} the candidates are that scanner's tiles of the query's stain (343 on average); in the \emph{all-stains gallery} they are all 4{,}454 of its tiles, so the correct match is still the same-stain tile and the other stains act as additional distractors.
Scanner-to-scanner retrieval serves as a reference.
We report top-1/5/10 accuracy.

\paragraph{(c) Scanner-to-phone probe transfer.}
We train classifiers of the 46 tissue types (chance balanced accuracy about 0.02)---a logistic-regression (linear) probe on standardised embeddings and a cosine $k$-nearest-neighbour probe ($k=20$)---on scanner tiles only, and test them on (i) scanner tiles and (ii) phone tiles of held-out locations, using 5-fold group-disjoint cross-validation (about 24{,}900 training tiles per fold).
We report balanced accuracy and its \emph{drop} (scanner minus phone). Because neighbouring fields of the same tissue core overlap but form different groups, this protocol largely measures whether a classifier trained on scanner images of a core still recognises it on phone images, that is, device transfer on tissue seen in training. As a sensitivity analysis we train and test within each stain, once with ordinary group folds and once keeping fields whose bounding boxes in the PLISM metadata overlap on the same side of each split (959 spatial clusters from 4{,}454 groups), so that no shared tissue area is on both sides. Because about half of the spatially held-out tiles belong to tissue types absent from that fold's training data, we also report results restricted to tiles whose tissue type was represented in training.
Confidence intervals are 95\% percentile intervals from 1{,}000 bootstrap resamples of field groups.

\paragraph{(d) Inexpensive adaptations.}
Within the same protocol we test:
\emph{per-device centring}, subtracting each device's mean embedding (for phones, the mean of the unlabelled test-fold tiles);
\emph{CORAL}~\cite{sun2016coral}, re-colouring the centred training features to the covariance of the unlabelled test-fold phone tiles (shrinkage 0.1) and adding the phone mean;
and \emph{few-shot adaptation}, adding $k\in\{1,5,10\}$ labelled phone tiles per class from \emph{training} locations to the training set.
Centring and CORAL are transductive (they see unlabelled test-phone tiles); few-shot adaptation is not. For the key comparison (UNI2-h without adaptation versus 10-shot H-optimus-0, the best adapted alternative in Table~\ref{tab:fixes}) we compute the difference on identical folds with a paired group bootstrap, repeated over three fold splits and few-shot draws.

\paragraph{(e) Per-phone analysis and image quality.}
We compute the drop for each phone separately.
As quality proxies we measure, per tile, sharpness as the variance of the Laplacian~\cite{pechpacheco2000focus} and mean HSV saturation.
For each phone, relative sharpness is its median tile sharpness divided by the median over scanners.
We correlate per-phone drop with these proxies by Spearman's $\rho$ over the six phones, per model and for the drop averaged over models (one value per phone, avoiding pseudo-replication).
At the tile level we correlate, within each phone, a tile's mean cosine similarity to its scanner counterparts with its log sharpness ratio relative to those counterparts.

\paragraph{Implementation details.}
Embeddings were extracted on Kaggle notebooks (2$\times$ NVIDIA T4 GPUs); analyses ran on CPU.
Probes use scikit-learn (logistic regression with $C=1$ and at most 200 iterations; grouped 5-fold splits with a fixed seed).
Code and results are available at \url{https://github.com/drhasnatzafar/plism-smartphone-fm}.

\section{Results}

\begin{table}[t]
\centering\small
\caption{Tissue-type probes trained on scanner tiles and tested on held-out locations. BA: balanced accuracy. Drop = scanner BA $-$ phone BA with 95\% registered-field-group bootstrap CI. Sorted by linear-probe drop.}
\label{tab:probe}\setlength{\tabcolsep}{3pt}
\begin{tabular}{lccccc}
\toprule
& \multicolumn{3}{c}{Linear probe} & \multicolumn{2}{c}{$k$NN probe} \\
\cmidrule(lr){2-4}\cmidrule(lr){5-6}
Encoder & Scanner BA & Phone BA & Drop [95\% CI] & Phone BA & Drop [95\% CI] \\
\midrule
UNI2-h        & 0.985 & \textbf{0.969} & \textbf{0.017} [0.013, 0.021] & \textbf{0.957} & \textbf{0.011} [0.004, 0.018] \\
Prov-GigaPath & 0.979 & 0.935 & 0.044 [0.038, 0.051] & 0.922 & 0.035 [0.024, 0.044] \\
H-optimus-0   & \textbf{0.988} & 0.936 & 0.052 [0.046, 0.058] & 0.917 & 0.057 [0.051, 0.064] \\
UNI           & 0.982 & 0.927 & 0.055 [0.048, 0.062] & 0.930 & 0.036 [0.026, 0.044] \\
Virchow2      & 0.985 & 0.929 & 0.056 [0.050, 0.063] & 0.876 & 0.088 [0.080, 0.096] \\
Phikon-v2     & 0.976 & 0.890 & 0.086 [0.080, 0.092] & 0.816 & 0.066 [0.058, 0.073] \\
DINOv2-L      & 0.893 & 0.746 & 0.147 [0.137, 0.158] & 0.708 & 0.122 [0.110, 0.134] \\
CONCH         & 0.922 & 0.741 & 0.182 [0.172, 0.190] & 0.819 & 0.091 [0.083, 0.099] \\
ViT-B/16 (ImageNet) & 0.895 & 0.670 & 0.225 [0.216, 0.233] & 0.698 & 0.145 [0.136, 0.153] \\
\bottomrule
\end{tabular}
\end{table}

\begin{figure}[t]
\centering
\includegraphics[width=\linewidth]{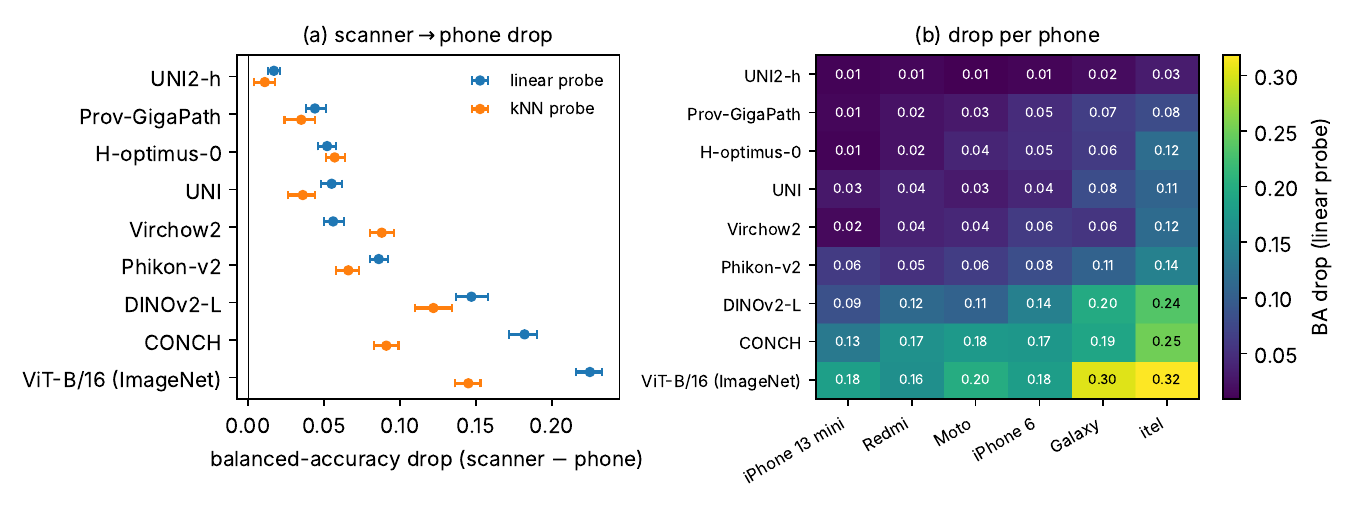}
\caption{(a) Balanced-accuracy drop from scanner to phone for linear and $k$NN probes (95\% registered-field-group bootstrap CIs). (b) Linear-probe drop per phone; phones ordered by mean drop across encoders.}
\label{fig:main}
\end{figure}

\subsection{All encoders degrade, but by very different amounts}\label{sec:probe}
On held-out scanner tiles, six of the seven pathology encoders are nearly indistinguishable (linear-probe BA 0.976--0.988; CONCH 0.922; Table~\ref{tab:probe}).
On phone photographs of the same held-out locations they separate sharply: the drop ranges from 0.017 for UNI2-h to 0.086 for Phikon-v2 and 0.182 for CONCH, against 0.225 for the ImageNet baseline (Fig.~\ref{fig:main}a).
Confidence intervals of UNI2-h and of the next-best encoder do not overlap.
Scanner accuracy broadly tracks phone accuracy (Spearman $\rho=0.88$ over the nine encoders, $0.86$ over the seven pathology encoders) but does not identify the best phone encoder: H-optimus-0 has the highest scanner BA but loses three times as much as UNI2-h, and CONCH, the only vision--language model, degrades more than the general-purpose DINOv2-L (drop 0.182 vs.\ 0.147).
The $k$NN probe gives the same picture with smaller drops for most encoders; CONCH's drop halves under $k$NN (0.091), suggesting that a linear head trained on scans exploits scanner-specific directions of the CONCH embedding.

\paragraph{Spatially disjoint sensitivity analysis.} Training and testing within each stain with ordinary group folds gives, on test tiles whose tissue type was represented in training (99.5\% of tiles), scanner balanced accuracy of 0.69--0.94 and drops close to those of Table~\ref{tab:probe} (UNI2-h 0.019, 95\% CI 0.015--0.024; other pathology encoders 0.062--0.124; Table~\ref{tab:within}). Keeping overlapping fields on the same side of each split leaves only 49\% of test tiles with their tissue type represented in training; on those tiles, scanner accuracy is 0.40--0.80 (UNI2-h 0.795, against 0.937 under ordinary folds). Because both the split and the evaluated tiles change, this difference cannot be attributed to overlapping fields alone. Several intermediate encoders change rank, and the ImageNet baseline's drop falls from 0.166 to 0.092, but UNI2-h has the smallest drop under every split examined (0.024, 95\% CI 0.010--0.036, against 0.054--0.092 for the other encoders, with non-overlapping intervals). Including the unsupported tiles pushes all accuracies towards the floor and compresses the drops (0.010--0.051).

\subsection{Cross-device retrieval of matched tissue fields}
\begin{table}[t]
\centering\small
\caption{Cross-device retrieval of the same registered field, top-1 accuracy averaged over device pairs. Same-stain: gallery of one scanner's tiles of the query's stain; all-stains: gallery of all of that scanner's tiles, with the correct match still the same-stain tile. The scanner$\to$scanner column serves as a reference.}
\label{tab:retrieval}
\begin{tabular}{lccc}
\toprule
Encoder & \multicolumn{2}{c}{Phone$\to$scanner} & Scanner$\to$scanner \\ & same-stain & all-stains & same-stain \\
\midrule
UNI           & \textbf{0.967} & \textbf{0.847} & \textbf{0.996} \\
H-optimus-0   & 0.933 & 0.776 & 0.991 \\
Prov-GigaPath & 0.925 & 0.716 & 0.987 \\
UNI2-h        & 0.921 & 0.754 & 0.974 \\
DINOv2-L      & 0.784 & 0.625 & 0.942 \\
Virchow2      & 0.771 & 0.601 & 0.939 \\
ViT-B/16 (ImageNet) & 0.765 & 0.570 & 0.935 \\
CONCH         & 0.758 & 0.529 & 0.947 \\
Phikon-v2     & 0.686 & 0.320 & 0.751 \\
\bottomrule
\end{tabular}
\end{table}

Retrieval (Table~\ref{tab:retrieval}) tests whether the embedding of a phone tile is closest to the scan of the same tissue, a prerequisite for content-based image search and case referral.
Four encoders retrieve the correct location as top-1 for more than 92\% of phone queries within the same stain; UNI leads (0.967 with the same-stain gallery, 0.847 with the all-stains gallery).
Retrieval and probe rankings largely agree but are not identical: Virchow2 transfers its classifier well (drop 0.056) but retrieves at the level of natural-image baselines, and Phikon-v2 is weak even scanner-to-scanner (0.751), suggesting that its raw embedding geometry is dominated by acquisition rather than tissue.
Retrieval and classification thus measure different properties, and an encoder chosen for a phone-based retrieval system need not be the one chosen for classification.

\subsection{Variation in transfer performance across smartphones}
Every encoder degrades most on the itel phone, a budget device (mean drop over encoders 0.157), followed by the Galaxy (0.121); the iPhone~13 mini is the easiest phone for six of nine encoders (mean 0.061; Fig.~\ref{fig:main}b).
The ordering of phones is consistent across encoders, suggesting a property of the images rather than of particular models.
Relative sharpness is negatively correlated with the drop for all nine encoders ($\rho$ from $-0.66$ to $-0.94$; exact permutation $p<0.05$, uncorrected, only for CONCH), and the drop averaged over encoders gives $\rho=-0.83$ (exact permutation $p=0.058$, $n=6$ phones; $-0.70$ to $-1.00$ when any one phone is omitted).
Mean saturation shows a positive but non-significant association ($\rho=0.60$, exact $p=0.24$).
With six phones these correlations are fragile, but the tile-level analysis points the same way without depending on the number of phones, although its outcome is embedding similarity rather than classification error: within every phone and for every encoder, tiles that are sharper relative to their scanner counterparts have embeddings closer to those counterparts (Spearman $\rho$ between 0.07 and 0.66, median 0.37, all $p<10^{-3}$, $n=4{,}454$ tiles per phone).
These results suggest that focus and optical quality contribute to the phone gap; with six phones and a weaker saturation association, they do not establish that sharpness matters more than colour. Because each phone was attached to a different discussion head, phone and optical path are also confounded, so these associations are exploratory.

\subsection{Inexpensive adaptations help weak encoders but do not close the gap}
\begin{table}[t]
\centering\small
\caption{Phone balanced accuracy of the linear probe with inexpensive adaptations. Centring and CORAL use unlabelled test-phone tiles (transductive); few-shot adds $k$ labelled phone tiles per class from training locations.}
\label{tab:fixes}
\begin{tabular}{lcccccc}
\toprule
Encoder & None & Centring & CORAL & 1-shot & 5-shot & 10-shot \\
\midrule
UNI2-h        & \textbf{0.969} & \textbf{0.970} & \textbf{0.967} & \textbf{0.970} & \textbf{0.974} & \textbf{0.976} \\
H-optimus-0   & 0.936 & 0.946 & 0.944 & 0.942 & 0.952 & 0.959 \\
UNI           & 0.927 & 0.945 & 0.944 & 0.933 & 0.952 & 0.955 \\
Prov-GigaPath & 0.935 & 0.942 & 0.936 & 0.936 & 0.945 & 0.950 \\
Virchow2      & 0.929 & 0.937 & 0.940 & 0.932 & 0.939 & 0.945 \\
Phikon-v2     & 0.890 & 0.907 & 0.907 & 0.898 & 0.915 & 0.919 \\
CONCH         & 0.741 & 0.788 & 0.792 & 0.752 & 0.786 & 0.801 \\
DINOv2-L      & 0.746 & 0.785 & 0.792 & 0.756 & 0.784 & 0.795 \\
ViT-B/16 (ImageNet) & 0.670 & 0.755 & 0.772 & 0.701 & 0.759 & 0.769 \\
\bottomrule
\end{tabular}
\end{table}

Table~\ref{tab:fixes} shows that the adaptations improve phone accuracy for every encoder except UNI2-h, where CORAL slightly lowers it (0.969 to 0.967), and the gains are largest where the gap is largest: CORAL lifts the ImageNet ViT by 10 points and CONCH and DINOv2-L by about 5.
Ten labelled phone tiles per class give similar gains without access to test data.
For the other pathology encoders the best adaptation adds at most 3 points; CONCH gains 6.
UNI2-h \emph{without} adaptation (0.969) is more accurate on phones than every other encoder with its best adaptation (at most 0.959, for 10-shot H-optimus-0). On identical folds it remained ahead over three fold splits and few-shot draws (paired group bootstrap differences $+0.010$ [0.005, 0.014], $+0.003$ [$-0.006$, 0.012] and $+0.013$ [0.009, 0.017]), and UNI2-h itself varies by about one point across fold splits (0.960--0.971). The three weakest encoders remain 17--21 points behind adapted UNI2-h.

\section{Discussion}

Across paired scanner and smartphone views, UNI2-h showed the smallest loss in tissue-type classification: in the within-stain spatial analysis, its balanced accuracy fell from 79.5\% to 77.1\% on held-out tiles with training support (2.4 points, 95\% CI 1.0--3.6). UNI led same-stain matched-field retrieval (96.7\% top-1). The preferred encoder on PLISM-sm therefore depended on the task.

\paragraph{Practical guidance.}
For a phone-based telepathology pipeline, choosing a robust frozen encoder gave at least as much as the best inexpensive correction we tested, without labelled phone images or test-time statistics.
Scanner performance broadly tracks phone performance but does not reveal which leading encoder transfers best or how much accuracy it loses, so the evaluation that matters must include phone images; PLISM-sm makes this possible at no cost.
Image acquisition is the second lever: degradation is associated with lower sharpness, so careful focusing and a stable phone mount deserve attention; we did not test colour correction directly.
If a few labelled phone images are available, few-shot adaptation is non-transductive: adding ten labelled phone tiles per class improved linear-probe balanced accuracy for all nine encoders (Table~\ref{tab:fixes}), whereas with a $k$NN probe it can lower accuracy (Appendix).

\paragraph{Relation to prior work.}
Our results extend centre- and scanner-level robustness studies, which also find large differences between pathology foundation models~\cite{dejong2025unrobust,komen2026pathorob}, to a shift that scanner benchmarks do not cover, and the rankings do not carry over.
Centre-level studies place Virchow2 among the most robust models and UNI2-h among the less robust~\cite{dejong2025unrobust,komen2026pathorob}, and a synthetic-perturbation benchmark ranks Phikon-v2 among the most robust~\cite{yajnik2026brittle}; on smartphone photographs, UNI2-h is the most robust encoder, Virchow2 retrieves poorly and Phikon-v2 is among the least robust pathology models.
Robustness to one kind of shift therefore cannot be assumed for another.
Our results also differ from an earlier task-specific study in which the scanner-to-smartphone gap was attributed mainly to colour and narrowed by colour augmentation~\cite{assaad2023thyroid}: for frozen foundation models, the drop was associated more with sharpness than with saturation, although with six phones this comparison is exploratory.

\paragraph{What makes an encoder robust to phones?}
Our study is observational and cannot isolate causes.
The most robust encoder, UNI2-h, is a larger successor of UNI (ViT-H) trained on more than 200 million tiles from H\&E and IHC slides~\cite{uni2h}; CONCH, trained on 1.17 million image--caption pairs~\cite{lu2024conch}, is among the least robust, although its $k$NN performance suggests that part of its degradation lies in the linear head.
Controlled comparisons of pre-training data and augmentation, and evaluation of robustness-oriented methods such as distillation~\cite{filiot2025distill} and contrastive post-training~\cite{kim2026spectra} on phone images, are natural next steps.
Stain normalisation, which improves robustness to centre differences for many foundation models~\cite{komen2026pathorob}, is a further candidate for smartphone images but adds a processing step that low-resource laboratories may not be able to maintain.

\paragraph{Limitations.}\label{sec:limits}
(i) All tissue comes from tissue microarrays of a single hospital, and the task---tissue-type classification---is easier and less clinically specific than diagnosis; absolute accuracies are therefore optimistic, while the \emph{relative} drops are the quantity of interest.
(ii) PLISM does not report patients or cores, and each stain is a separate serial section with its own coordinates; our group-disjoint splits keep each registered field on one side of a split but do not exclude adjacent sections of the same region, or the same core or patient, from the other side. This could inflate scanner and phone accuracies, and need not affect them equally. Overlapping fields of the same core also fall into different groups; in a spatially disjoint within-stain analysis, scanner accuracy on tissue types represented in training falls to 0.40--0.80, so absolute accuracies reflect tissue seen in training, although UNI2-h keeps the smallest scanner-to-phone drop; intermediate encoders change rank.
(iii) Six phones limit the device-level correlations; we therefore add a tile-level analysis and avoid pooling models as independent observations.
(iv) The phone images in PLISM were captured under controlled conditions (phones fixed on a discussion microscope and triggered simultaneously) and registered to scans; hand-held photographs in routine practice will be more variable.
(v) CONCH v1.5 could not be loaded with our software stack, and H-optimus-1 and H0-mini were not available to us at the time of writing.
(vi) We measure the transfer of tissue-type features, not clinical performance; clinical use would require validation on diagnostic tasks, with smartphone images captured in routine practice and assessed against pathologist diagnoses.

\section{Conclusion}
Pathology foundation models do not uniformly survive the smartphone.
On registered phone and scanner images of the same tissue, the seven pathology encoders lose between 1.7 and 18.2 points of balanced accuracy (natural-image baselines 14.7 and 22.5), with differences between pathology encoders that scanner benchmarks do not reveal.
The loss is largest on the itel P33 and is associated with lower image sharpness, and unadapted UNI2-h remained slightly more accurate than the best adapted alternative, 10-shot H-optimus-0.
We hope that smartphone images become a standard part of foundation-model evaluation, as they are a realistic route to digital pathology where scanners are unaffordable.

\paragraph{Data and code availability.}
PLISM is available under CC~BY~4.0~\cite{ochi2024plism}. Code and results: \url{https://github.com/drhasnatzafar/plism-smartphone-fm}.

\paragraph{Acknowledgements.}
We thank the authors of PLISM for releasing the dataset. This work received no specific funding. Experiments were run on Kaggle notebooks. The authors used a large language model (Claude, Anthropic) to assist with code development and with drafting and editing the manuscript. All experiments, results and references were checked by the authors, who take full responsibility for the content.

\paragraph{Ethics statement.}
This study used only a publicly available, de-identified dataset (PLISM, CC~BY~4.0); no new human data were collected, so no ethics approval was required.

\paragraph{Competing interests.}
The authors declare no competing interests.

\bibliographystyle{unsrtnat}
\bibliography{refs}

\appendix
\section{Spatially disjoint sensitivity analysis}
\begin{table}[ht]
\centering\small\setlength{\tabcolsep}{3pt}
\caption{Linear probes trained and tested within each stain, pooled over the 13 stains. Ordinary: group-disjoint folds. Spatial: overlapping fields kept on the same side of each split (959 clusters). Both are restricted to test tiles whose tissue type was represented in training (99.5\% of test tiles for ordinary folds, 49\% for spatial folds). Drop = scanner BA $-$ phone BA with 95\% cluster-bootstrap CI. Including unsupported tiles, spatial drops are 0.010--0.051 (all results are in the code repository).}
\label{tab:within}
\begin{tabular}{lcccccc}
\toprule
& \multicolumn{3}{c}{Ordinary folds, supported tiles} & \multicolumn{3}{c}{Spatial folds, supported tiles} \\
\cmidrule(lr){2-4}\cmidrule(lr){5-7}
Encoder & Scanner & Phone & Drop [95\% CI] & Scanner & Phone & Drop [95\% CI] \\
\midrule
UNI2-h & 0.937 & 0.918 & 0.019 [0.015, 0.024] & 0.795 & 0.771 & 0.024 [0.010, 0.036] \\
Prov-GigaPath & 0.909 & 0.847 & 0.062 [0.051, 0.072] & 0.736 & 0.682 & 0.054 [0.038, 0.071] \\
H-optimus-0 & 0.925 & 0.858 & 0.068 [0.061, 0.075] & 0.777 & 0.698 & 0.079 [0.064, 0.096] \\
UNI & 0.913 & 0.851 & 0.062 [0.055, 0.070] & 0.728 & 0.652 & 0.076 [0.060, 0.101] \\
Virchow2 & 0.918 & 0.837 & 0.081 [0.072, 0.092] & 0.770 & 0.678 & 0.092 [0.074, 0.111] \\
Phikon-v2 & 0.905 & 0.811 & 0.094 [0.085, 0.104] & 0.705 & 0.625 & 0.080 [0.068, 0.099] \\
CONCH & 0.812 & 0.688 & 0.124 [0.115, 0.133] & 0.587 & 0.500 & 0.087 [0.070, 0.111] \\
DINOv2-L & 0.694 & 0.579 & 0.115 [0.107, 0.123] & 0.397 & 0.337 & 0.060 [0.047, 0.080] \\
ViT-B/16 (ImageNet) & 0.743 & 0.578 & 0.166 [0.155, 0.177] & 0.435 & 0.343 & 0.092 [0.077, 0.110] \\
\bottomrule
\end{tabular}
\end{table}

\section{Model weights}
Encoders were loaded from the following public checkpoints (Hugging Face unless stated):

\begin{center}\small
\begin{tabular}{ll}
\toprule
Encoder & Checkpoint \\
\midrule
UNI & \texttt{MahmoodLab/uni} \\
UNI2-h & \texttt{MahmoodLab/UNI2-h} \\
Prov-GigaPath & \texttt{prov-gigapath/prov-gigapath} \\
H-optimus-0 & \texttt{bioptimus/H-optimus-0} \\
Virchow2 & \texttt{paige-ai/Virchow2} \\
Phikon-v2 & \texttt{owkin/phikon-v2} \\
CONCH v1 & \texttt{MahmoodLab/conch} \\
DINOv2-L & timm \texttt{vit\_large\_patch14\_dinov2.lvd142m} \\
ViT-B/16 & timm \texttt{vit\_base\_patch16\_224.augreg\_in21k\_ft\_in1k} \\
\bottomrule
\end{tabular}
\end{center}

\section{Supplementary figures}
\begin{figure}[ht]
\centering
\includegraphics[width=0.48\linewidth]{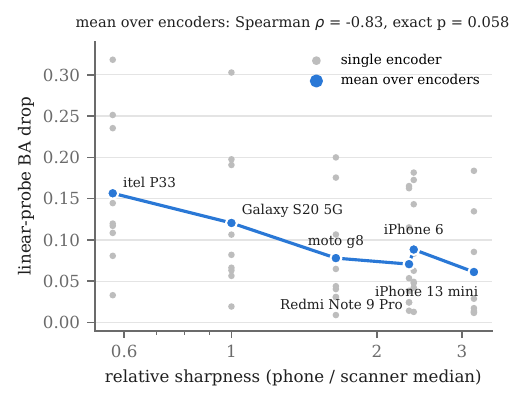}\hfill
\includegraphics[width=0.48\linewidth]{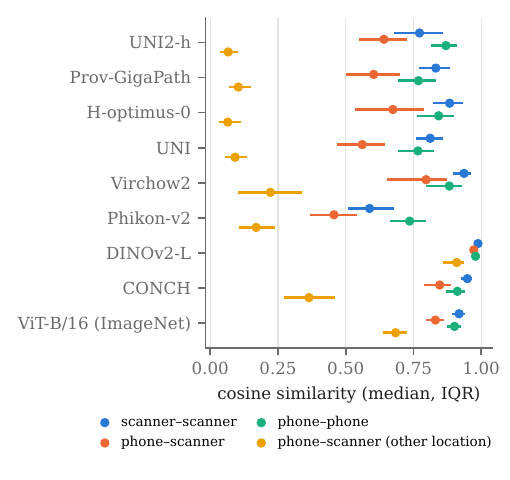}
\caption{Left: linear-probe balanced-accuracy drop per phone versus relative sharpness (median Laplacian variance of the phone divided by the scanner median, log scale). Grey points are single encoders; blue points and line are the mean over the nine encoders. Right: paired cosine similarities per encoder (median and interquartile range) for scanner--scanner, phone--scanner and phone--phone pairs of the same location, and phone--scanner pairs of different locations as a reference.}
\end{figure}

\begin{figure}[ht]
\centering
\includegraphics[width=0.48\linewidth]{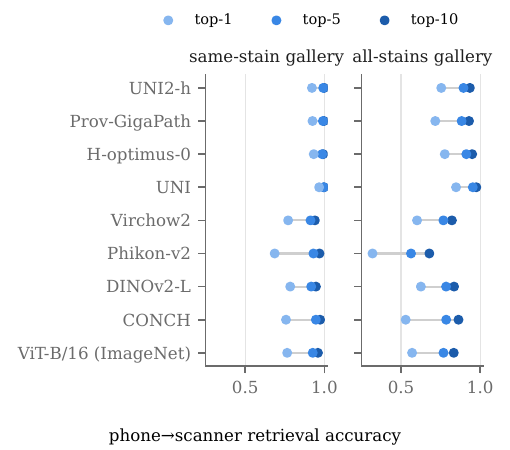}\hfill
\includegraphics[width=0.48\linewidth]{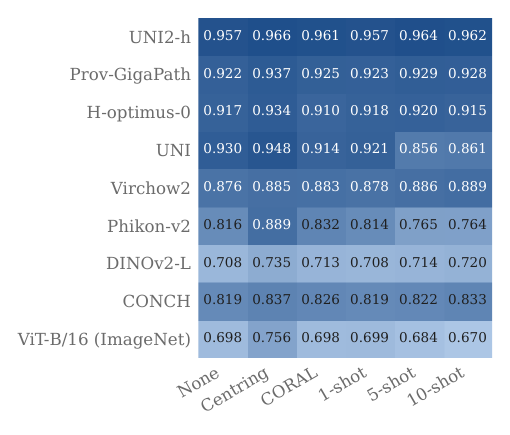}
\caption{Left: phone$\to$scanner retrieval accuracy (top-1, top-5, top-10) with same-stain and all-stains galleries. Right: phone balanced accuracy of the $k$NN probe under the inexpensive adaptations (the linear probe is in Table~\ref{tab:fixes}); unlike the linear probe, few-shot adaptation lowers $k$NN accuracy for UNI, Phikon-v2 and the ImageNet ViT.}
\end{figure}

\end{document}